# RoboColon: Evidence-Grounded Multi-Agent Collaboration for Trustworthy Polyp Diagnosis

Authors: Jiawei Gao[a], Jie Xu[a], Qin Wang[a], Junhu Fu[a], Yi Guo[ab*], Yuanyuan Wang[ab*].

*Corresponding authors.

E-mail addresses:

jwgao24@m.fudan.edu.cn (J. Gao),
jie_xu18@fudan.edu.cn (J. Xu),
wangqin23@m.fudan.edu.cn (Q. Wang),
jhfu21@m.fudan.edu.cn (J. Fu),
guoyi@fudan.edu.cn (Y. Guo),
yywang@fudan.edu.cn (Y. Wang).

Affiliations:

a. College of Biomedical Engineering, Fudan University, Shanghai 200433, China.
b. Key Laboratory of Medical Imaging Computing and Computer Assisted Intervention (MICCA) of Shanghai. Shanghai 200032, China.

# Abstract

Accurate polyp image diagnosis requires visual and clinical evidence. Lacking explicit evidence constraints, the reasoning processes of vision-language models often yield plausible yet inaccurate diagnoses. Multi-agent debate frameworks, which has recently emerged, attempt to mitigate this bias by introducing diverse perspectives through free-form discussions. However, such free-form discussions lack explicit evidence constraints, resulting unsupported reasoning and textual noise spread during the interaction. To address these issues, we propose RoboColon, a diagnostic pipeline that employs multi-agent debate with iterative correction to achieve concise, evidence-based polyp image diagnosis. **First**, to lay a foundation for the diagnosis, we design a novel evidence extraction process, where we invoke task-specific evidence models for lesion localization, guideline retrieval and segmentation. **Second**, we propose PolypDebate, a staged claim-level debate paradigm, where agents independently formulate diagnoses, cross-review one another’s claims, and revise those less reliable claims, ultimately to generate the final diagnosis. This staged process restricts the discussion scope to suppress textual noise while grounding diagnostic claims in visual and clinical guideline evidence. **Finally,** we propose PolypTrust, a matrix that enhances diagnostic accuracy by evaluating multi-agents’ responses through confidence scoring and selecting the most reliable answer to construct the final diagnosis. Experiments demonstrate that RoboColon outperforms single-agent and multi-agent baselines by an average of 5%, achieving an average LLM-Score of 88.09 for report-level quality, a Colon-DLC score of 82.50 for attribute-level correctness, and a Textual-NSR of 0.83 for the noise ratio. These results demonstrate that RoboColon enables more evidence-grounded and concise polyp diagnosis, suppressing unsupported diagnostic content.

# 1. Introduction

Polyp image diagnosis is a comprehensive visual interpretation task, characterizing lesion attributes and generating clinically descriptions. Existing medical vision-language models (VLMs) typically formulate medical image diagnosis as an end-to-end conditional generation process [1], [2], [3]. Previous studies have shown that VLMs may increasingly rely on language priors and statistical co-occurrence biases when visual grounding is insufficient [4], [5], [6]. Building on the multimodal reasoning capabilities of VLMs, a single diagnostic agent remains constrained by the biases of its backbone model, resulting in single-model biases.

Inspired by clinical multidisciplinary team (MDT) consultations, multi-agent debate frameworks have emerged to mitigate single-model biases in medical reasoning and diagnosis [7], [8], [9], [10]. In these systems, multiple agents independently analyze the same case, assume complementary clinical roles, exchange diagnostic opinions, and iteratively refine a collective decision. However, most existing methods rely on unconstrained, free-form discussions driven by broad diagnostic objectives [7], [8]. Without explicit discourse constraints, iterative discussions may accumulate textual noise, which consists of irrelevant or diagnostically unsupported content, weakening the alignment among visual findings, guideline evidence and diagnostic conclusions.

As illustrated in Figure 1, existing agent methods for polyp image diagnosis face two major challenges. (1) **Claim-Evidence Misalignment.** Diagnostic claims are generated from the agent’s internal multimodal representations but are not explicitly verified against clinical evidence. For subtle polyp findings, this may cause an agent to incorrectly infer lesion type, color, texture, or location. (2) **Uncontrolled Noise Propagation.** During free-form agent discussion, an incorrect statement introduced by one agent may be inherited by other agents through the shared interaction history. In polyp diagnosis, speculative descriptions of lesion morphology or unsupported clinical interpretations may accumulate across discussion rounds, reducing the reliability of the final diagnosis.

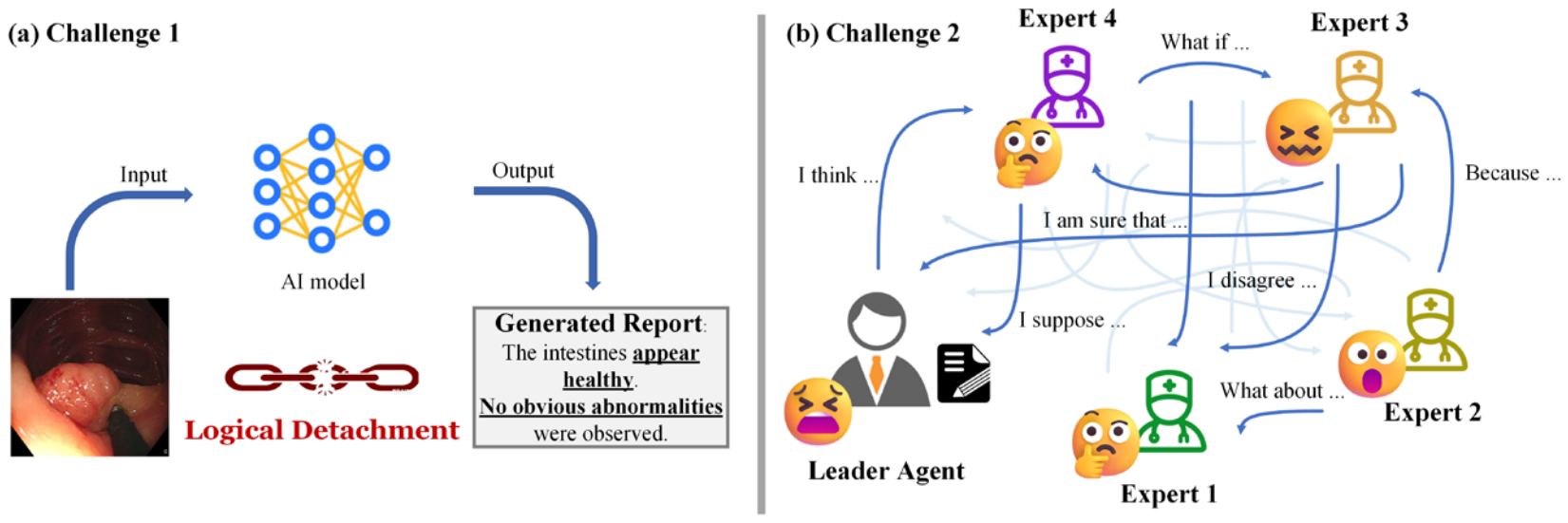

Figure 1. Existing challenges in polyp image diagnosis. Challenge 1 demonstrates the current misalignment between reasoning conclusions and inputs, which is typically caused by a lack of image-based evidence supervision during the reasoning process. Challenge 2 highlights that existing free-form multi-agent discussion methods lack structural organization, resulting in disorganized discussion processes and excessive textual noise.

To address these limitations, we propose **RoboColon**, an evidence-grounded multi-agent debate framework that restructures free-form collaboration into claim-level debate and iterative correction, to improve the accuracy and trustworthiness of polyp image diagnosis. RoboColon provides all agents with a shared multimodal evidence package and organizes collaboration into independent diagnosis, cross-agent review, claim-level revision, and reliability-aware consensus. An attribute-wise reliability matrix further models the complementary competence of heterogeneous experts and selects the most reliable candidate for each diagnostic attribute, which are finally integrated into the final diagnosis. In summary, our main contributions are as follows:

- We propose **RoboColon**, a polyp image diagnostic pipeline based on staged multi-agent discussion to achieve concise, evidence-based polyp image diagnosis. RoboColon addresses the lack of evidence guidance in existing reasoning processes while reducing textual noise in diagnostic content, enabling accurate and concise diagnosis.
- We design **PolypDebate**, a debate-and-revision protocol that transforms report-level free-form interaction into structured claim-level diagnosis, enabling unsupported findings to be identified and corrected during collaboration.
- We propose **PolypTrust**, a matrix that quantifies the diagnostic capabilities of different agents across different polyp characteristics. This quantification not only reveals capability differences among agents, but also enables the system to compare their reliability coefficients and select appropriate candidate responses for the final diagnosis.
- Experiments across three benchmarks show consistent improvements over both single-agent and multi-agent baselines. Stage-wise and expert-wise analyses further demonstrate that the gains arise from iterative cross-agent correction and complementary expert integration rather than from a particular backbone model, proving that an effective debate process successfully unlocks the potential of multi-agent systems.

## 2. Related Works

### 2.1. Vision-Language Models for Medical Agents

Vision-language models (VLMs) have offered a flexible paradigm for medical image analysis. General-purpose VLMs, such as Qwen-VL[2] and Intern-VL[1], have demonstrated exceptional performance in multimodal reasoning tasks. Specifically in the medical domain, pioneering works such as Med-Flamingo [11], LLaVA-Med [12], RadFM [13], and Med-PaLM M [14] have successfully adapted VLMs to support biomedical conversations. MedGemma[15] further enhanced medical image understanding through large-scale image-text training, while MedRegA[16] introduced regional reasoning for lesion grounding. Despite these advancements, existing visual evidence and clinical guidelines are typically treated merely as auxiliary inputs rather than mandatory constraints. This limitation is particularly relevant to polyp image diagnosis, where visually similar lesions and subtle differences in attributes such as type, color, and texture can make case-specific evidence difficult to interpret.

## 2.2. Medical Multi-Agent Reasoning

In recent years, multi-agent collaboration has emerged as a new paradigm for medical reasoning and diagnosis, inspired in part by clinical multidisciplinary team (MDT) consultation. These methods enable multiple agents to propose solutions, peer-review feedback, and iteratively revise conclusions. Dang et al. [17] proposed HM-RAG for multimodal video understanding through hierarchical multi-agent reasoning and knowledge retrieval. Ge et al. [18] improved diagnostic reliability through contrastive learning and quality-aware adaptive fusion. MDAgents [7] dynamically adjusts collaboration structures according to case complexity, while MAC[8] simulates multidisciplinary consultations under agent supervision. MAM[19] distributes multimodal tasks among specialized agents. MedChat[20] integrates vision models and language agents for glaucoma diagnosis, whereas MESHAgents[10] utilizes a multidisciplinary team to evaluate associations between imaging phenotypes and non-imaging factors. Most existing frameworks still rely heavily on relatively free-form interactions guided by broad diagnostic objectives, allowing redundant or unsupported content to propagate across agents, obscuring the link between observable polyp characteristics and the final diagnosis.

# 3. Methodology

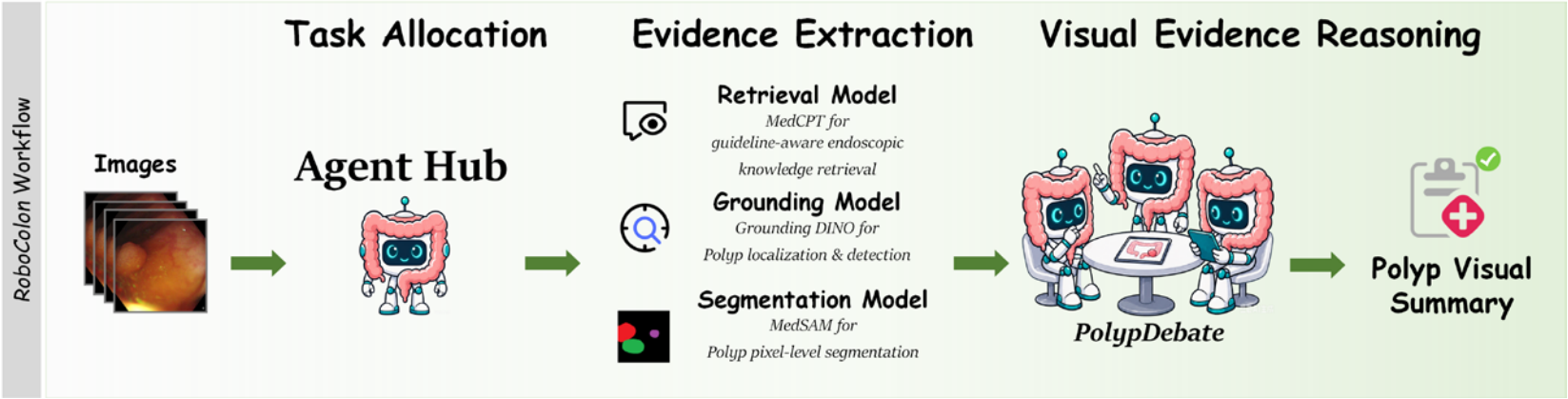

Figure 2. The figure shows an overview of the RoboColon workflow, which includes three stages: task allocation, evidence extraction, and visual evidence reasoning. It explains the entire process of how the agent extracts evidence from images and submits it to multiple experts for discussion.

An overview of the proposed RoboColon framework and its key components are presented in Figure 2. RoboColon contains two functional components: the Agent Hub coordinates task-specific evidence models to construct case-specific evidence, while the agents use this shared evidence to perform PolypDebate.

## 3.1. RoboColon Workflow

Given an endoscopic image, RoboColon first constructs a multimodal evidence package using the Agent Hub, which is powered by DeepSeek-V4-Flash[21]. As illustrated in Figure 2, the image is fed into Grounding DINO [22] to detect suspected polyp regions and provided to MedSAM [23] for segmentation. All image samples share a standardized retrieval query that requests established criteria for colorectal polyp classification from the European Society of Gastrointestinal Endoscopy (ESGE) [24] and the American Society for Gastrointestinal Endoscopy (ASGE) [25], including the Paris morphological classification and NICE/JNET optical classification criteria. MedCPT [26] ranks candidate passages by query relevance and retrieves the highest-ranked passage. The localization results, segmentation masks, and retrieved guidelines are integrated into a structured evidence package associated with each image and subsequently provided to all diagnostic agents for PolypDebate.

## 3.2. PolypDebate Workflow

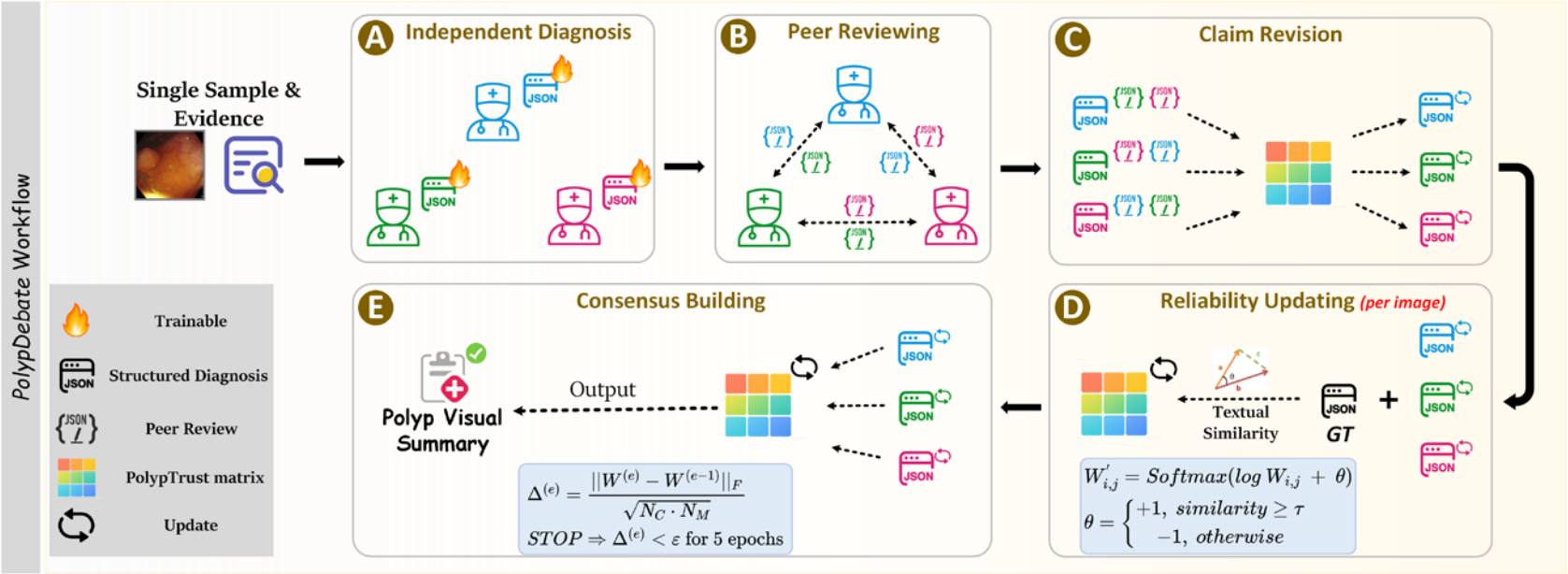

Figure 3. Figure 3 explains the details of the PolypDebate multi-expert discussion. Each sample goes through steps like independent diagnosis and peer review to finally get a diagnostic conclusion.

Following evidence extraction from the aforementioned specialized models, the image, together with its multimodal evidence, is fed into our carefully designed PolypDebate, which is a multi-agents debate workflow. Three debate agents, Qwen [2], MedGemma [15], and InternVL [1], are denoted as $\mathrm{Agen}t_1$, $\mathrm{Agen}t_2$, $\mathrm{Agen}t_3$, respectively. We formulate polyp diagnosis as a set of five complementary claim types in $K = \{type, count, location, color, texture\}$.

***Independent Diagnosis*** We first fine-tune the three agents to follow a predefined structured diagnostic template. During training, the agents learn to generate outputs using the claim-level JSON format. Given an endoscopic image and its associated evidence, each agent independently fills the empty template with sample-specific diagnostic content during inference. For each claim $k$, the output of $\mathrm{Agent}_i$ contains a diagnostic value and a confidence score

$$D_{i,k} = \left(V_{i,k}, C_{i,k}\right), \qquad i \in \{1,2,3\} \tag{1}$$,

where $V_{i,k}$ denotes the textual diagnosis generated by $\mathrm{Agent}_i$ for claim $k$, and $C_{i,k} \in [0,1]$ denotes the agent’s confidence in that diagnosis. The confidence score is a self-reported scalar generated by the diagnostic agent, representing the agent's confidence in its own answer. The complete independent diagnosis generated by $\mathrm{Agent}_i$ is represented as

$$D_i = \{D_{i,type}, D_{i,count}, D_{i,location}, D_{i,color}, D_{i,texture}\} \tag{2}$$.

***Peer Reviewing*** After independent diagnosis, the structured diagnosis generated by each agent is sent to the other two agents for review. Each reviewer evaluates the target diagnosis report by claim and is instructed to output both a suggested revision and a self-reported confidence score indicating its confidence in the proposed alternative. For example, when $\mathrm{Agent}_j$ reviews the report of $\mathrm{Agent}_i$, its review of claim $k$ is represented as

$$R_{j \to i,k} = \left(S_{j \to i,k}, C_{j \to i,k}^{review}\right) \tag{3}$$,

where $S_{j \to i,k}$ is the suggested revision for claim $k$, and $C_{j \to i,k}^{review} \in [0,1]$ is the reviewer’s self-reported confidence in this suggestion. The full review suggestion generated by $\mathrm{Agent}_j$ to $\mathrm{Agent}_i$ is represented as

$$R_{j \to i} = \{R_{j \to i,type}, R_{j \to i,count}, R_{j \to i,location}, R_{j \to i,color}, R_{j \to i,texture}\} \tag{4}$$.

***PolypTrust Matrix*** We propose a reliability matrix, PolypTrust, which maintains the system’s estimate of each agent’s reliability for each type of diagnostic claim. Specifically, PolypDebate employs three debate agents $\mathrm{Agent}_1$, $\mathrm{Agent}_2$, $\mathrm{Agent}_3$, and each agent is required to produce a structured diagnosis covering five polyp characteristics. Therefore, PolypTrust should model 3 debate agents and 5 polyp characteristics, so we define the reliability matrix as

$$\boldsymbol{W} = \left[w_{i,j}\right] \in R^{\mathbb{3} \times \mathbb{5}} \tag{5}$$,

where $w_{i,j}$ denotes the system-level reliability assigned to agent $i$ for generating claims about characteristic $K_j$. An example of a reliability matrix is shown in Figure 4. For each characteristic, the reliability scores of the three agents are constrained to form a normalized distribution

$$w_{i,j} \geq 0, \qquad \sum_{i=1}^{3} w_{i,j} = 1 \tag{6}$$.

| | type | count | location | color | texture |
|---|---|---|---|---|---|
| **Agent1** | 0.29 | 0.30 | 0.30 | 0.32 | 0.33 |
| **Agent2** | 0.35 | 0.36 | 0.33 | 0.30 | 0.30 |
| **Agent3** | 0.36 | 0.34 | 0.37 | 0.38 | 0.37 |

Figure 4. A toy example of a reliability matrix. Each row represents a model, each column represents a specific polyp characteristic, and each element indicates the system reliability of the model for that specific characteristic.

We initialize the reliability matrix as a uniform matrix $\boldsymbol{W}^{(\mathbf{0})} = 1/3 \times \mathbf{1}_{3 \times 5}$, which assumes that all agents initially possess the same level of competence for all five characteristics and avoids introducing an preference toward any particular agent.

***Claim Revision*** For each characteristic, PolypDebate compares the original claim with the two peer suggestions and retains or replaces the claim according to their reliability-aware scores. Consider the revision of claim $k$ in the report of $\text{Agen}t_1$. Three candidate responses are available, which are $(V_{1,k}, C_{1,k})$, $(S_{2 \to 1,k}, C_{2 \to 1,k}^{review})$ and $(S_{3 \to 1,k}, C_{3 \to 1,k}^{review})$. The selection scores of the three candidates are calculated based on the PolypTrust matrix as $Q_{1,k} = w_{1,k} \times C_{1,k}$, $Q_{2 \to 1,k} = w_{2,k} \times C_{2 \to 1,k}^{review}$, $Q_{3 \to 1,k} = w_{3,k} \times C_{3 \to 1,k}^{review}$. The candidate with the highest score is selected as

$$Q_{1,k}^{*} = max(Q_{1,k}, Q_{2 \to 1,k}, Q_{3 \to 1,k}) \qquad (7),$$

that the value and confidence associated with this candidate become the revised result for claim $k$. Therefore, we use $(V_{1,k}^{rev}, C_{1,k}^{rev})$ to represent the diagnostic content and its associated confidence level for the modified claim $k$. The same operation is applied to the other claims and agents.

***Reliability Updating*** For claim $k$, the revised values generated by the three agents are compared with the original ground-truth text annotation $G_k$. Sentence-BERT [27] is used to calculate the pairwise cosine similarity between predicted and ground-truth texts, and the calculation method is as follows

$$Sim_{i,k} = S - BERT(V_{i,k}^{rev}, G_k) \qquad (8),$$

that a larger similarity indicates that the generated claim is more semantically consistent with the ground-truth annotation. We then convert the similarity score into a discrete reward–penalty signal using a predefined threshold $\tau$

$$\theta_{i,k} = \begin{cases} +1, Sim_{i,k} \geq \tau \\ -1, Sim_{i,k} < \tau \end{cases} \qquad (9).$$

When the similarity reaches or exceeds $\tau$, the claim is regarded as consistent with the ground truth, and $\mathrm{Agen}t_i$ receives a positive reward for claim $k$. Otherwise, the claim is regarded as incorrect, and the agent receives a negative penalty. We transform the current reliability into log space and apply the reward or penalty additively:

$$Z_{i,k} = log\, w_{i,k} + \theta_{i,k} \tag{10},$$

where $Z_{i,k}$ is the intermediate reliability logit. The logarithmic transformation converts the constrained reliability coefficient into an unconstrained score. The three intermediate logits are then normalized using Softmax as:

$$w'_{i,k} = \frac{exp(Z_{i,k})}{\sum_{j=1}^{3} exp(Z_{j,k})} \tag{11}.$$

Let $\boldsymbol{W}^{(e)}$ denote the reliability matrix obtained at the end of the $e$-th epoch. We measure the difference between the matrices obtained after two consecutive epochs. The variation is defined as

$$\Delta^{(e)} = \frac{\left|W^{(e)} - W^{(e-1)}\right|_F}{\sqrt{N_c \times N_M}} \tag{12},$$

where $|\cdot|_F$ denotes the Frobenius norm, $N_c$ is the number of polyp characteristics, and $N_M$ is the number of debating agents. This normalization makes $\Delta^{(e)}$ directly reflect the average variation of the reliability coefficients between two consecutive epochs. Training is stopped when $\Delta^{(e)}$ remains below $\varepsilon$ for $X$ consecutive epochs.

***Consensus Building*** The aggregation is performed independently for each claim. For claim $k$, the consensus scores of the three agents are computed as $F_{1,k} = w'_{1,k} \times C_{1,k}^{rev}$, $F_{2,k} = w'_{2,k} \times C_{2,k}^{rev}$, $F_{3,k} = w'_{3,k} \times C_{3,k}^{rev}$. The largest score is selected as $F'_k = max(F_{1,k}, F_{2,k}, F_{3,k})$. The final value and confidence of claim $k$ are taken from the corresponding revised diagnosis as $D_k^{final} = (V_k^{final}, C_k^{final})$, and the final diagnosis is represented as

$$D^{final} = \{D_{type}^{final}, D_{count}^{final}, D_{location}^{final}, D_{color}^{final}, D_{texture}^{final}\} \tag{13}.$$

To convert the final diagnosis into a fluent language description, we apply a deterministic text template. An example is *“Based on the current image, the system has identified {count} suspected polyp regions, primarily located at {location}. The color of this region appears as {color}, and its surface texture appears as {texture}; based on a comprehensive assessment, it most closely resembles a {type}. The corresponding detection bounding box is {bbox}, and the segmentation result is {mask}”.*

# 4. Experiments and Results

## 4.1. Experiment Settings

### 4.1.1. Datasets and Implementation Details

We adopt SUN-SEG[28], CVC-ClinicDB[29], and CVC-ColonDB[30] as the datasets. Detailed dataset statistics are provided in Table 1. For categorical evaluation, all samples are mapped to five predefined polyp types [28]. Accuracy and macro-averaged AUC are calculated over these predefined categories rather than reporting class-specific results separately. All experiments were conducted on the PyTorch platform. The method was trained and evaluated using an NVIDIA Tesla A100 GPU. To ensure uniform input dimensions and computational efficiency, all images were resized to $256 \times 256$. Grounding DINO, MedSAM, and MedCPT are adopted as pre-trained evidence extraction models.

Table 1. Summary of the datasets used in the experiment.

| Dataset | Total | Train | Val | Test |
| --- | --- | --- | --- | --- |
| SUN-SEG | 48504 | 33953 | 4850 | 9701 |
| CVC-ClinicDB | 612 | 428 | 61 | 123 |
| CVC-ColonDB | 380 | 266 | 38 | 76 |

### 4.1.2. Hyperparameter Settings

In RoboColon, the number of diagnostic characteristics and agents are set to $N_c = 5$ and $N_M = 3$, corresponding to the five predefined polyp attributes and three diagnostic agents, respectively. During reliability updating, a similarity threshold of $\tau = 0.8$ is adopted. The variation between two consecutive reliability matrices is calculated, and the threshold is set to $\varepsilon = 0.001$. Training is considered converged when the matrix variation remains below $\varepsilon$ for $X = 5$ consecutive epochs. The maximum number of training epochs is set to 200. All hyperparameters of the comparison methods follow their original papers [2], [15], [1], [8], [7], [10].

### 4.1.3. Comparison Methods

Baselines are grouped into single-agent, free-form multi-agent, and structured multi-agent methods. This grouping evaluates the benefit of multi-agent collaboration and structured interaction. Single-agent methods include Qwen2.5[2], MedGemma[15], and InternVL[1]. Free-form multi-agent discussion methods include MAC[8] and MDAgents [7]. Specifically, MAC simulates multidisciplinary consultations through free opinion exchange under a supervisor, while MDAgents dynamically assigns and synthesizes responses from individual or collaborative clinician teams. Structured multi-agent discussion methods include MESHAgents[10]. MESHAgents establishes an explicit staged interaction and iterative feedback loop.

#### 4.1.4. Evaluation Indices

We evaluate the generated polyp diagnostic results from classification accuracy, linguistic quality, attribute-level descriptive accuracy, and the proportion of irrelevant textual content. Specifically, we employ Accuracy(Acc), AUC, LLM-Score[31], Colon-DLC[31], and Textual Noise-to-Signal Ratio[32]. Given N test samples, Accuracy is calculated as $Acc = 1/N * \sum_{i=1}^{N}(\widehat{y_i} = y_i)$, where $y_i$ and $\widehat{y_i}$ denote the ground-truth and predicted polyp-type labels of the i-th sample, respectively. For AUC, we adopt a one-vs-rest strategy for multi-class evaluation. The final AUC is obtained by macro-averaging over all $K$ categories: $macro - AUC = 1/K * \sum_{k=1}^{K} AUC_k$.

LLM-Score evaluates the overall quality of a diagnostic report using the point-wise LLM-as-a-judge[33] paradigm, employing GPT-4o as the evaluator based on four dimensions, which are fluency, relevance, content consistency, and clinical rationality. Each dimension is assigned a score within 0–100, and the overall LLM-Score is calculated as the mean of the four scores. A higher score indicates better quality. Following [31], Colon-DLC is adopted to evaluate attribute-level diagnostic correctness for the five predefined polyp characteristics, including type, count, location, color, and texture. One positive and one negative question are constructed for each characteristic based on the ground-truth annotation. Each question is scored from 0 to 100, and the higher the better. We report the respective averages of the positive and negative questions as Colon-DLC-Positive (Pos) and Colon-DLC-Negative (Neg), and their overall mean as the overall Colon-DLC score. Following [32], Textual Noise-to-Signal Ratio (Textual-NSR) is adopted to quantify the amount of irrelevant or unsupported content in a generated diagnostic report. Each report is first segmented into sentences and classified as *Evidence* or *Noise*. Let $N_{noise}$ and $N_{evidence}$ denote the numbers of *Noise* and *Evidence* sentences, respectively. Textual-NSR is calculated as $N_{noise}/N_{evidence}$, where a lower value indicates that a larger proportion of the diagnosis is supported by diagnostic evidence and that less textual noise is present.

### 4.2. Experiment Results

This section presents the comparison between RoboColon and current state-of-the-art methods, followed by ablation studies and in-depth analyses of the contributions of various architectural components.

### 4.2.1. Comparison with SOTA Methods

Table 2. Quantitative comparison results with SOTA methods on LLM-score (LSC) and Colon-DLC-Positive (Pos) and Colon-DLC-Negative (Neg) metrics on CVC-ClinicDB.

| Type | Method | CVC-ClinicDB | | |
| --- | --- | --- | --- | --- |
| | | *LSC*↑ | *Pos*↑ | *Neg*↑ |
| Single Agent | Qwen2.5 | $83.70_{\pm 0.91}$ | $67.41_{\pm 1.81}$ | $67.71_{\pm 1.66}$ |
| | MedGemma | $81.73_{\pm 1.56}$ | $68.85_{\pm 2.04}$ | $69.15_{\pm 1.59}$ |
| | InternVL | $80.12_{\pm 1.93}$ | $70.02_{\pm 2.21}$ | $70.33_{\pm 1.52}$ |
| Free-form Agent | MAC | $\mathbf{89.42_{\pm 1.21}}$ | $76.15_{\pm 1.13}$ | $77.86_{\pm 0.77}$ |
| | MDAgents | $85.10_{\pm 1.95}$ | $76.52_{\pm 1.91}$ | $79.24_{\pm 1.10}$ |
| Structured Agent | MESHAgents | $85.77_{\pm 1.39}$ | $78.32_{\pm 0.48}$ | $78.23_{\pm 2.09}$ |
| | RoboColon | $89.31_{\pm 1.57}$ | $\mathbf{80.76_{\pm 0.82}}$ | $\mathbf{83.89_{\pm 0.90}}$ |

Table 3. Quantitative comparison results with SOTA methods on LLM-score (LSC) and Colon-DLC-Positive (Pos) and Colon-DLC-Negative (Neg) metrics on CVC- ColonDB.

| Type | Method | CVC-ColonDB | | |
| --- | --- | --- | --- | --- |
| | | *LSC*↑ | *Pos*↑ | *Neg*↑ |
| Single Agent | Qwen2.5 | $70.23_{\pm 1.62}$ | $66.53_{\pm 0.83}$ | $59.84_{\pm 0.74}$ |
| | MedGemma | $67.80_{\pm 1.83}$ | $64.65_{\pm 1.70}$ | $61.26_{\pm 1.62}$ |
| | InternVL | $65.81_{\pm 1.98}$ | $63.11_{\pm 2.17}$ | $62.42_{\pm 2.08}$ |
| Free-form Agent | MAC | $78.31_{\pm 1.36}$ | $75.68_{\pm 1.81}$ | $74.42_{\pm 1.38}$ |
| | MDAgents | $80.91_{\pm 2.19}$ | $75.04_{\pm 1.29}$ | $73.73_{\pm 1.64}$ |
| Structured Agent | MESHAgents | $81.80_{\pm 1.24}$ | $79.13_{\pm 1.98}$ | $75.07_{\pm 1.71}$ |
| | RoboColon | $\mathbf{85.22_{\pm 1.72}}$ | $\mathbf{79.23_{\pm 1.38}}$ | $\mathbf{80.05_{\pm 0.89}}$ |

Table 4. Quantitative comparison results with SOTA methods on LLM-score (LSC) and Colon-DLC-Positive (Pos) and Colon-DLC-Negative (Neg) metrics on SUN-SEG.

| Type | Method | SUN-SEG | | |
| --- | --- | --- | --- | --- |
| | | *LSC↑* | *Pos↑* | *Neg↑* |
| Single Agent | Qwen2.5 | $80.10_{\pm 1.06}$ | $70.27_{\pm 1.32}$ | $74.88_{\pm 1.48}$ |
| | MedGemma | $82.01_{\pm 0.94}$ | $69.47_{\pm 1.44}$ | $73.98_{\pm 1.80}$ |
| | InternVL | $83.58_{\pm 0.83}$ | $68.82_{\pm 1.53}$ | $73.24_{\pm 2.02}$ |
| Free-form Agent | MAC | $85.26_{\pm 1.29}$ | $75.31_{\pm 1.41}$ | $83.54_{\pm 2.05}$ |
| | MDAgents | $85.63_{\pm 0.59}$ | $77.18_{\pm 1.60}$ | $84.22_{\pm 2.09}$ |
| Structured Agent | MESHAgents | $83.02_{\pm 1.99}$ | $77.10_{\pm 1.10}$ | $82.18_{\pm 2.13}$ |
| | RoboColon | $\mathbf{89.73_{\pm 1.85}}$ | $\mathbf{82.56_{\pm 0.85}}$ | $\mathbf{88.49_{\pm 1.51}}$ |

Table 5. Quantitative comparison results with SOTA methods on Textual-NSR and inference speed.

| Type | Method | CVC-ClinicDB | CVC-ColonDB | SUN-SEG | *Inference Time (s/sample)* |
| --- | --- | --- | --- | --- | --- |
| | | *Textual-NSR↓* | | | |
| Single Agent | Qwen2.5 | $\mathbf{0.87_{\pm 0.14}}$ | $1.24_{\pm 0.21}$ | $0.55_{\pm 0.13}$ | 8.10 |
| | MedGemma | $1.15_{\pm 0.14}$ | $1.21_{\pm 0.35}$ | $0.63_{\pm 0.09}$ | 6.05 |
| | InternVL | $1.37_{\pm 0.15}$ | $1.19_{\pm 0.43}$ | $0.69_{\pm 0.03}$ | 13.25 |
| Free-form Agent | MAC | $4.74_{\pm 0.36}$ | $5.86_{\pm 0.40}$ | $3.43_{\pm 0.35}$ | 145.08 |
| | MDAgents | $5.27_{\pm 0.34}$ | $6.34_{\pm 0.32}$ | $4.17_{\pm 0.37}$ | 181.24 |
| Structured Agent | MESHAgents | $2.47_{\pm 0.26}$ | $2.56_{\pm 0.25}$ | $2.33_{\pm 0.24}$ | 157.47 |
| | RoboColon | $1.06_{\pm 0.15}$ | $\mathbf{0.91_{\pm 0.20}}$ | $\mathbf{0.53_{\pm 0.09}}$ | 119.38 |

We first analyze the overall report quality and attribute-level descriptive performance on the three datasets. Table 2, Table 3 and Table 4 present the quantitative comparison of RoboColon with the baseline methods across three datasets. RoboColon achieves the best performance in eight of nine metrics, with an average score of 84.36, surpassing MESHAgents by 4.29 points. On CVC-ClinicDB, RoboColon achieves a competitive LSC of 89.31 and the highest Pos and Neg scores. On CVC-ColonDB and SUN-SEG, RoboColon consistently outperforms all baselines across the three metrics. Notably, RoboColon improves Neg scores by 4.27–4.98 points across all datasets, demonstrating its effectiveness in suppressing incorrect diagnostic claims and enhancing attribute-level diagnostic accuracy.

Table 5 presents the comparison of Textual-NSR and inference time across three datasets. RoboColon achieves the lowest average NSR of 0.83, ranking first on CVC-ColonDB and SUN-SEG. Compared with MAC, MDAgents, and MESHAgents, RoboColon reduces average Textual-NSR by 82.2%, 84.2%, and 66.0%, respectively. Although slower than single-agent methods, RoboColon achieves the shortest inference time among multi-agent methods (119.38 s/sample), reducing latency by 17.7%–34.1%. These results demonstrate that RoboColon effectively suppresses textual noise while improving multi-agent collaboration efficiency.

### 4.2.2. Classification Performance

Table 6. Quantitative comparison of type classification performance.

| Method | CVC-ClinicDB | | CVC-ColonDB | | SUN-SEG | |
| --- | --- | --- | --- | --- | --- | --- |
| | $Acc\uparrow$ | $mAUC\uparrow$ | $Acc\uparrow$ | $mAUC\uparrow$ | $Acc\uparrow$ | $mAUC\uparrow$ |
| Qwen2.5 | $0.67_{\pm 0.12}$ | $0.71_{\pm 0.01}$ | $0.65_{\pm 0.13}$ | $0.68_{\pm 0.17}$ | $0.72_{\pm 0.16}$ | $0.78_{\pm 0.11}$ |
| MedGemma | $0.69_{\pm 0.03}$ | $0.74_{\pm 0.04}$ | $0.66_{\pm 0.19}$ | $0.70_{\pm 0.15}$ | $0.71_{\pm 0.19}$ | $0.75_{\pm 0.19}$ |
| InternVL | $0.70_{\pm 0.09}$ | $0.76_{\pm 0.06}$ | $0.66_{\pm 0.05}$ | $0.71_{\pm 0.09}$ | $0.70_{\pm 0.21}$ | $0.75_{\pm 0.11}$ |
| MAC | $0.77_{\pm 0.11}$ | $0.84_{\pm 0.08}$ | $0.73_{\pm 0.12}$ | $0.78_{\pm 0.22}$ | $0.77_{\pm 0.12}$ | $0.82_{\pm 0.12}$ |
| MDAgents | $0.75_{\pm 0.07}$ | $0.78_{\pm 0.05}$ | $0.74_{\pm 0.14}$ | $0.79_{\pm 0.08}$ | $0.76_{\pm 0.02}$ | $0.81_{\pm 0.05}$ |
| MESHAgents | $0.78_{\pm 0.08}$ | $0.84_{\pm 0.09}$ | $0.77_{\pm 0.17}$ | $0.82_{\pm 0.21}$ | $0.79_{\pm 0.14}$ | $0.83_{\pm 0.10}$ |
| RoboColon | $\mathbf{0.82_{\pm 0.10}}$ | $\mathbf{0.89_{\pm 0.11}}$ | $\mathbf{0.79_{\pm 0.18}}$ | $\mathbf{0.82_{\pm 0.16}}$ | $\mathbf{0.83_{\pm 0.16}}$ | $\mathbf{0.87_{\pm 0.21}}$ |

To further evaluate categorical diagnostic performance, Table 6 compares all methods using Acc and mAUC. RoboColon achieves the highest Acc of 0.82, 0.79, and 0.83 on CVC-ClinicDB, CVC-ColonDB, and SUN-SEG, respectively, outperforming the strongest baselines by 2–4 percentage points. For mAUC, RoboColon achieves the best or joint-best results of 0.89, 0.82, and 0.87, respectively. These results demonstrate the effectiveness of RoboColon in enhancing polyp classification through multi-agent collaboration.

### 4.2.3. Case Study

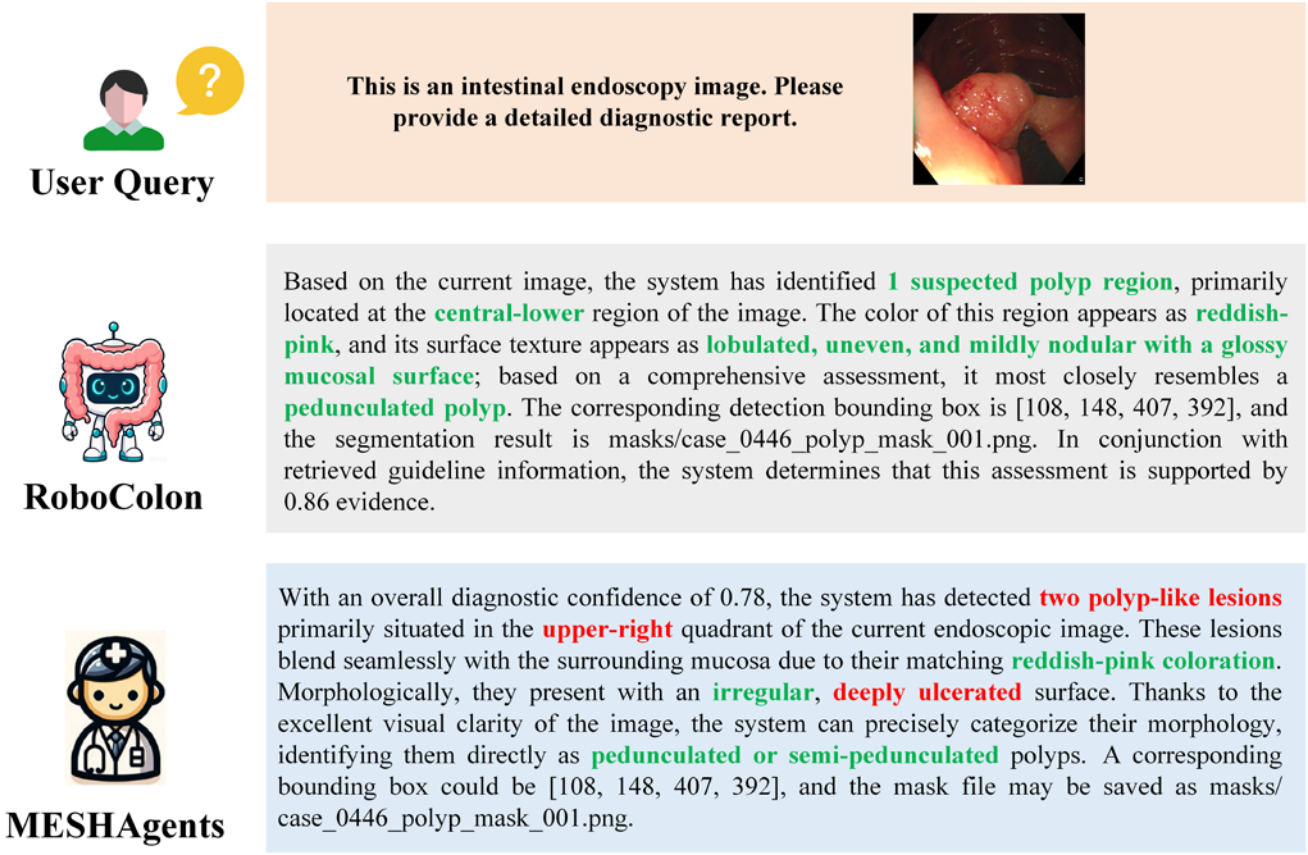

Figure 5. Visualization of inference results comparing RoboColon with other methods. Green highlighting indicates correct or valuable content, while red indicates incorrect or invalid information.

Figure 5 compares the diagnostic reports generated by RoboColon and MESHAgents. Both methods correctly identify the lesion's reddish-pink coloration and pedunculated morphology. However, MESHAgents misidentifies the lesion count and location while introducing unsupported findings such as deep ulceration. In contrast, RoboColon accurately identifies a single polyp in the central-lower region and characterizes its surface texture. This comparison illustrates RoboColon's ability to improve diagnostic accuracy and suppress unsupported claims through evidence-grounded collaboration.

### 4.2.4. Ablation Study

#### 4.2.4.1. Effect of External Evidence

Table 7. Experimental results of ablating different evidence extraction components. R, G, and S represent retrieval, grounding, and segmentation, respectively.

| R G S | CVC-ClinicDB | | CVC-ColonDB | | SUN-SEG | |
| --- | --- | --- | --- | --- | --- | --- |
| | *LSC*↑ | *Colon-DLC*↑ | *LSC*↑ | *Colon-DLC*↑ | *LSC*↑ | *Colon-DLC*↑ |
| ✕✕✕ | $78.55_{\pm 2.00}$ | $68.03_{\pm 1.72}$ | $74.86_{\pm 0.45}$ | $65.36_{\pm 1.94}$ | $78.92_{\pm 0.96}$ | $70.16_{\pm 2.10}$ |
| ✕✓✓ | $86.73_{\pm 2.01}$ | $80.71_{\pm 1.31}$ | $82.03_{\pm 1.86}$ | $77.97_{\pm 0.84}$ | $87.28_{\pm 0.88}$ | $83.86_{\pm 2.06}$ |
| ✓✕✓ | $85.84_{\pm 1.91}$ | $77.68_{\pm 1.69}$ | $81.40_{\pm 2.14}$ | $74.47_{\pm 1.84}$ | $86.04_{\pm 0.95}$ | $81.15_{\pm 1.65}$ |
| ✓✓✕ | $86.61_{\pm 2.22}$ | $78.51_{\pm 1.77}$ | $82.16_{\pm 1.46}$ | $75.25_{\pm 1.89}$ | $85.92_{\pm 1.29}$ | $80.16_{\pm 1.50}$ |
| ✓✓✓ | $\mathbf{89.31_{\pm 1.57}}$ | $\mathbf{82.33_{\pm 0.85}}$ | $\mathbf{85.22_{\pm 1.72}}$ | $\mathbf{79.64_{\pm 1.14}}$ | $\mathbf{89.73_{\pm 1.85}}$ | $\mathbf{85.53_{\pm 1.18}}$ |

We investigate whether these evidence sources contribute to the final diagnostic performance. Table 7 evaluates the contribution of different evidence extraction components. Removing all evidence sources reduces LSC and Colon-DLC by an average of 10.64 and 14.65 points, respectively. Grounding and segmentation contribute substantial improvements, with their removal decreasing Colon-DLC by 4.73 and 4.53 points on average, respectively. Guideline retrieval provides smaller but consistent gains across all datasets. These results highlight the dominant contribution of visual evidence and the complementary role of clinical guidelines in enhancing diagnostic performance.

#### 4.2.4.2. Effect of Different Diagnostic Stages

Figure 6 illustrates the progressive performance improvements across three diagnostic stages. Peer review and claim revision (C) improve LSC by 5.22–12.09 points over independent diagnosis (A). Reliability-aware consensus building (E) further improves LSC and Colon-DLC by 2.24–5.18 and 4.03–5.00 points, respectively, while reducing Textual-NSR across all datasets. These results demonstrate that staged collaboration enhances diagnostic accuracy and suppresses textual noise through cross-agent verification and reliability-aware aggregation.

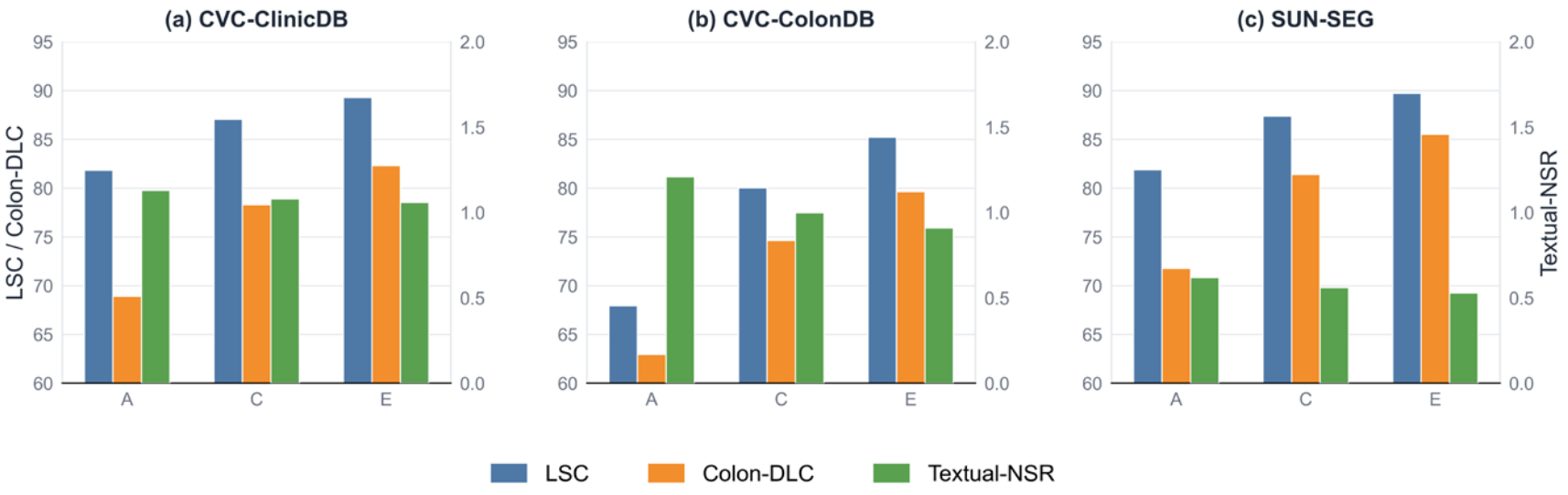

Figure 6. A quantitative presentation of the contribution of different intermediate stages: independent diagnosis (A), claim revision and peer review (C), and consensus building (E).

## 5. Discussion

Agent-based polyp image diagnosis faces three progressive challenges, which are single-agent biases, noise propagation in free-form discussions, and claim-evidence misalignment. Accordingly, we discuss how RoboColon addresses these limitations through multi-agent debate, structured reliability-aware coordination, and explicit evidence grounding.

### 5.1. From Single-Agent Diagnosis to Multi-Agent Cross-Verification

A single vision-language model provides only one reasoning trajectory for a given endoscopic image. This limitation is particularly relevant to polyp diagnosis, where subtle differences in lesion morphology, color, texture, and spatial appearance may lead different models to produce different interpretations. Consequently, relying on one diagnostic agent makes it difficult to distinguish a consistently supported finding from a model-specific error.

PolypDebate addresses this limitation by introducing multiple heterogeneous diagnostic agents and allowing their predictions to be cross-verified at the level of individual polyp characteristics. The experimental results demonstrate the benefit of this transition. As shown in Table 2, Table 3, Table 4, this effect is particularly evident on CVC-ColonDB, where peer reviewing and claim revision improve *LSC* by 12.09 points and *Colon-DLC* by 11.67 points over independent diagnosis, suggesting that complementary agent judgments can correct errors that persist in standalone predictions, highlighting cross-verification rather than simply increasing the number of models as the primary benefit of multi-agent diagnosis.

## 5.2. From Free-Form Discussion to Structured Collaboration

Traditionally, agents communicate through relatively unconstrained natural-language discussions. Incorrect, redundant, or unsupported statements introduced by one participant may be repeated or inherited by subsequent agents.

RoboColon transforms multi-agent interaction from report-level free-form discussion into structured claim-level collaboration. PolypDebate assigns explicit objectives to independent diagnosis, peer reviewing, claim revision, and consensus building, while restricting diagnostic interaction to five predefined polyp characteristics. As shown in Figure 6, On CVC-ColonDB, this consensus stage provides an additional 5.18-point gain in *LSC* and a 5.00-point gain in *Colon-DLC* after peer reviewing and claim revision, while reducing *Textual-NSR* to 0.91, indicating that PolypTrust not only suppresses noisy information but also facilitates the selection of more reliable diagnostic claims. These findings reveal that the effectiveness of a multi-agent system depends not merely on increasing the number of participating models, but on explicitly constraining their interaction and modeling their complementary capabilities.

## 5.3. From Generated Diagnoses to Case-Specific Evidence Alignment

Existing diagnostic methods lack tight alignment between generated diagnostic claims and case-specific evidence, as visual findings and clinical knowledge are often incorporated only implicitly during reasoning, resulting mutually consistent but image-unsupported hallucinations.

RoboColon establishes tight alignment by providing all diagnostic agents with a shared multimodal evidence package before collaborative reasoning. The evidence ablation experiments support this role of external evidence. As shown in Table 7, on CVC-ColonDB, removing the complete evidence package reduces *LSC* by 10.36 points and *Colon-DLC* by 14.28 points. The case study in Figure 5 shows the same tendency, where RoboColon avoids unsupported lesion regions and morphological descriptions observed in the comparison method.These observations highlight that the generated diagnosis is progressively constrained by case-specific visual findings, clinical criteria, and structured claim verification.

## 5.4. Limitations and Future Work

The current system relies primarily on limited public datasets rather than real-world datasets. The collaboration of multiple models inevitably entails high computational overhead, and the diagnostic scope is restricted to intestinal polyps. Future work will incorporate multi-center clinical data, employ model quantization, and expand the diagnostic scope to broader gastrointestinal abnormalities.

# 6. Conclusion

In this paper, we propose RoboColon, a staged multi-agent diagnostic pipeline that combines evidence-grounded substage reasoning with an attribute-wise reliability matrix to achieve accurate and trustworthy polyp image diagnosis. Extensive experiments and ablation studies on three datasets demonstrate that RoboColon outperforms existing methods, while effectively reducing textual noise and improving diagnostic precision. Our work provides a practical framework for evidence-based endoscopic image interpretation and offers a promising foundation for future multi-agent medical diagnosis. Codes will be available at gjw0573/robocolon.

# 7. CRediT authorship contribution statement

**Jiawei Gao**: Writing – review & editing, Writing – original draft, Visualization, Methodology, Conceptualization. **Jie Xu**: Writing – review & editing, Investigation. **Qin Wang**: Writing – review & editing, Investigation. **Junhu Fu**: Writing – review & editing, Investigation. **Yi Guo**: Writing – review & editing, Project administration. **Yuanyuan Wang**: Writing – review & editing, Supervision, Project administration.

# 8. Acknowledgments

This work was supported by National Natural Science Foundation of China (Grant No 62531004, 62371139).

## 9. Data availability

Datasets used in this paper are publicly available.